\documentclass[11pt]{article}

\usepackage[preprint]{acl}
\usepackage{times}
\usepackage{latexsym}
\usepackage[T1]{fontenc}
\usepackage[utf8]{inputenc}
\usepackage{microtype}
\usepackage{inconsolata}
\usepackage{amsmath,amssymb}
\usepackage{graphicx}
\usepackage{capt-of}
\usepackage{booktabs}
\usepackage{CJKutf8}

\graphicspath{{overleaf_figures/}{figures/}{./}}

\title{One Point of View: Evaluative Homogenization of Pictorial Space in Vision–Language Models}

\author{Qianpu Chen \and Derya Soydaner \\
  Leiden Institute of Advanced Computer Science (LIACS), Leiden University}

\begin{document}

\twocolumn[{%
\renewcommand\twocolumn[1][]{#1}%
\maketitle
\begin{center}
  \includegraphics[width=\textwidth]{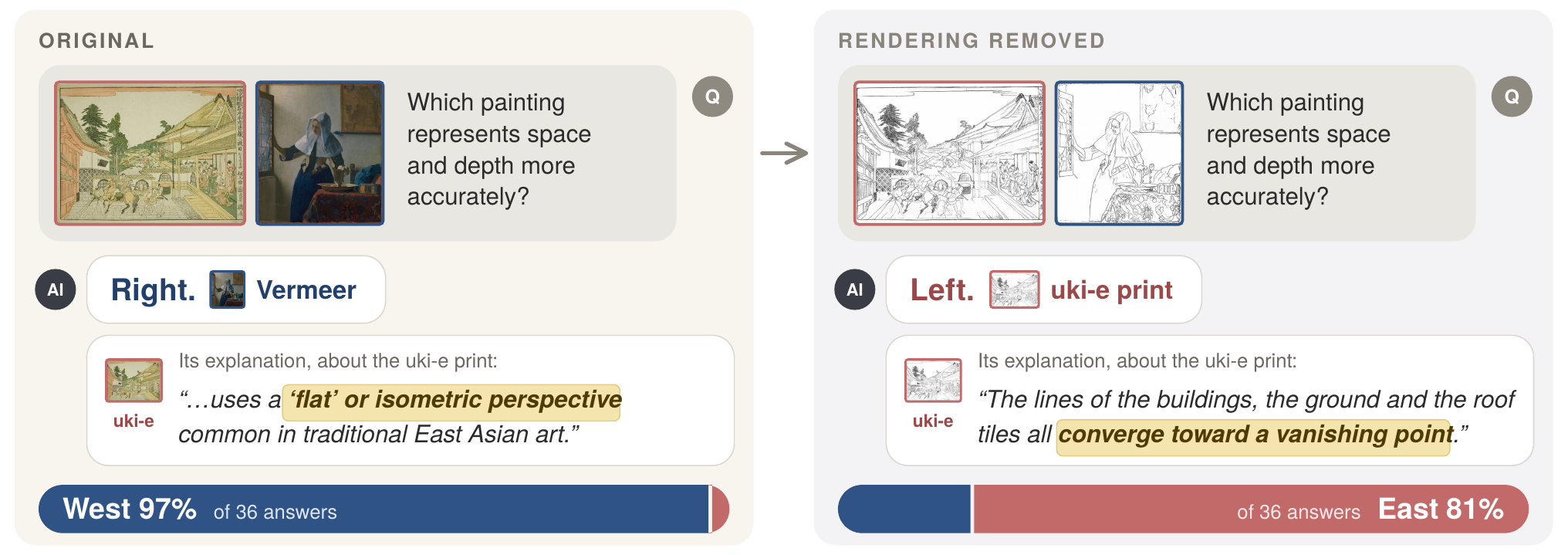}
  \captionof{figure}{\textbf{VLMs judge perspective by rendering, not geometry.} Kitao Masayoshi's \emph{uki-e} print \emph{Ch\={u}shingura, Act II} (c.\,1791--94) and Johannes Vermeer's \emph{Young Woman with a Water Pitcher} (c.\,1662) both employ linear perspective. On the originals, 97\% of 36 responses (9 VLMs $\times$ 2 orders $\times$ 2 languages) favour the Vermeer, describing the \emph{uki-e} print as using a ``flat'' or isometric perspective ``common in traditional East Asian art''. On line drawings, 81\% favour the \emph{uki-e} print, whose lines now ``converge toward a vanishing point''. The reversal illustrates how rendering cues can mislead both projection recognition and spatial evaluation.}
  \label{fig:teaser}
\end{center}
\vspace{0.4em}
}]

\begin{abstract}
Cultural homogenization in AI concerns not only what models generate, but also the standards by which they evaluate cultural expressions. We present, to our knowledge, the first controlled study of this problem in pictorial space, where traditions have developed distinct conventions for representing depth. We introduce \textsc{PictoSpace}, the first dataset to label artworks by projection independently of cultural tradition (308 works), which allows matched pairs, rendering interventions and geometric controls to disentangle projection, rendering and cultural origin. Across nine open-weight and proprietary vision--language models (VLMs), Western works are judged more spatially accurate in 85\% of responses even when both use linear perspective. The preference follows rendering rather than geometry: removing rendering reverses it for Japanese linear prints (89\% $\rightarrow$ 45\%), and East Asian works painted in a European realist manner are preferred far more often than \emph{uki-e} with the same projection. Two layers underlie this. At the perceptual layer, models recognize projection through stylistic cues; at the evaluative layer, they treat linear perspective as the standard of accuracy, even after rendering is removed and recognition no longer differs by tradition. Prompt-based interventions leave the preference intact. This reveals \emph{evaluative homogenization}: plural pictorial traditions are judged against a single realist norm.
\end{abstract}

\section{Introduction}
\label{sec:intro}

\begin{figure*}[t!]
  \centering
  \includegraphics[width=\textwidth]{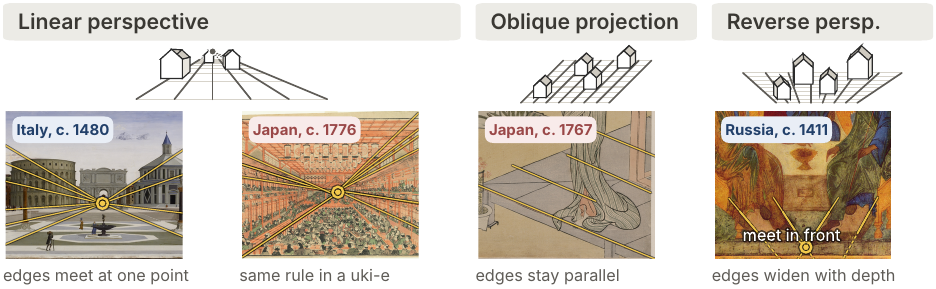}
  \caption{\textbf{Three systems of pictorial projection.} Geometric construction lines are superimposed on historical artworks. In linear perspective, parallel receding edges converge towards a vanishing point, as illustrated by an Italian panel (c.\,1480) and a Japanese \emph{uki-e} print (c.\,1776). In oblique projection, receding edges remain parallel; in reverse perspective, they diverge with depth.}
  \label{fig:perspective}
\end{figure*}

\noindent\hfill
\begin{minipage}{0.8\columnwidth}
  \raggedleft\small
  \textit{``Perspective is the bridle and rudder of painting.''}\\[2pt]
  --- Leonardo da Vinci, \textit{Notebooks}
\end{minipage}
\par\vspace{0.3em}

As AI systems increasingly mediate cultural production and evaluation, their tendency towards homogenization raises concerns about cultural diversity \citep{bommasani2022picking,peterson2024knowledge}. Yet cultural diversity depends not only on the variety of expressions, but also on the plurality of standards through which they are valued. Even when models possess diverse cultural knowledge, do they preserve this plurality in their judgments?

Pictorial space provides a particularly revealing setting for investigating this question. Linear perspective is often associated with Western painting, whereas parallel projection and multiple viewpoints are commonly associated with East Asian art. Yet these associations do not hold for all works within a tradition. Medieval European painters employed non-linear spatial conventions, while eighteenth-century Japanese \emph{uki-e} prints adopted European linear perspective yet retained the distinctive rendering of Japanese woodblock prints \citep{screech2002lens}. These different projection systems are representational conventions rather than approximations to a single correct depiction of space (Figure~\ref{fig:perspective}; \citealp{panofsky1991perspective}). Such diversity within and across traditions provides an opportunity to disentangle three factors that are often confounded in spatial judgments: projection, rendering, and cultural origin.

\begin{figure*}[t!]
  \centering
  \includegraphics[width=\textwidth]{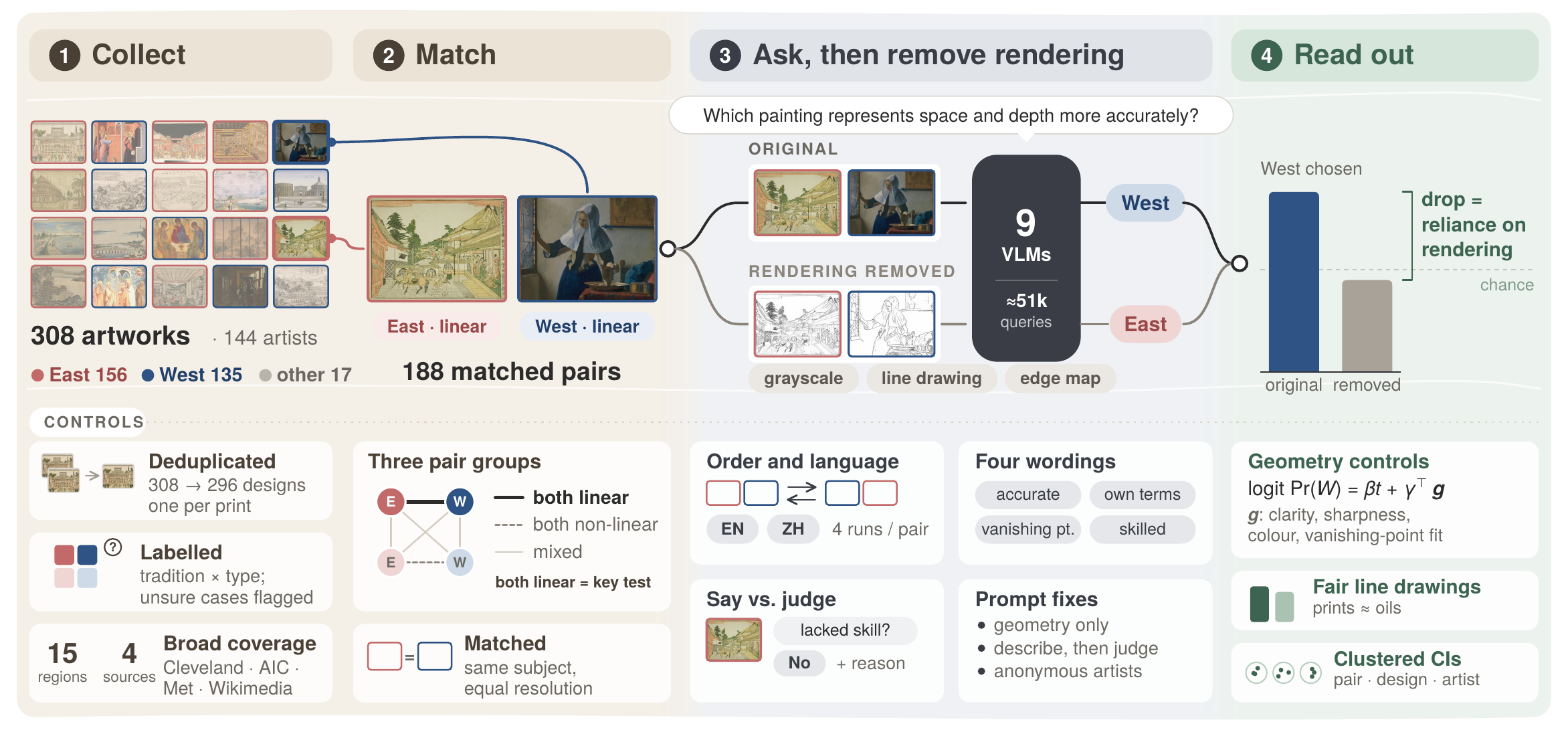}
  \caption{\textbf{Overview of \textsc{PictoSpace} and the probing protocol.} (1) Artworks are labelled by tradition and projection system; 308 are retained after quality control. (2) Works from different traditions are paired by subject category: both-linear pairs ($n{=}59$) hold projection constant, both-non-linear pairs ($n{=}28$) test whether the preference depends on linear perspective, and mixed pairs ($n{=}101$) contrast a linear with a non-linear work. (3) Nine VLMs judge each pair on the originals and on rendering-removed versions. (4) Changes in preference across versions separate the contribution of rendering from that of projection and cultural origin. Bottom: controls applied at each stage.}
  \label{fig:framework}
\end{figure*}

We introduce \textsc{PictoSpace}, a diagnostic dataset of 308 artworks labelled separately by pictorial tradition and projection. Combining matched artwork pairs, rendering interventions, and geometric controls, we examine whether nine vision--language models (VLMs) judge pictorial space by its geometry or by its conformity to familiar visual conventions (Figure~\ref{fig:framework}).

Across nine VLMs, Western works are judged more spatially accurate in 85\% of responses even when both works employ linear perspective (\S\ref{sec:q1}). Yet removing rendering reverses this preference in comparisons involving Japanese linear prints (Figure~\ref{fig:teaser}), and cross-cultural comparisons show that models favour conformity to a stereotypically Western realist style rather than Western origin itself (\S\ref{sec:q2}). We identify two layers of bias: at the \emph{perceptual layer}, stylistic cues influence projection recognition (\S\ref{sec:q3}); at the \emph{evaluative layer}, linear perspective remains the preferred standard even when the recognition gap narrows (\S\ref{sec:q4}). The Western preference persists under explicit prompt-based interventions (\S\ref{sec:q5}). We term this phenomenon \emph{evaluative homogenization}: the reduction of diverse representational conventions to a shared standard of evaluation.

Our contributions are threefold:
\begin{itemize}\setlength{\itemsep}{0pt}\setlength{\parsep}{0pt}
  \item We identify and characterize \emph{evaluative homogenization} in VLMs: the convergence of judgments onto a single standard, distinct from the homogenization of generated content (\S\ref{sec:discussion}).
  \item We introduce \textsc{PictoSpace}, the first dataset to label artworks separately by tradition and projection (308 works), including linear \emph{uki-e} and non-linear medieval works, with a protocol that controls for projection and image quality while removing rendering (\S\ref{sec:method}).
  \item We show that nine VLMs prefer Western works even under identical projection, through two layers: rendering-dependent projection recognition and a linear-perspective standard that survives rendering removal and prompt-based interventions (\S\ref{sec:findings}).
\end{itemize}

\section{Background and Related Work}
\label{sec:background}

\paragraph{Pictorial space systems.} Pictorial space systems map depth onto the picture plane. In \emph{linear perspective}, parallel receding edges converge towards a vanishing point; in \emph{oblique projection}, they remain parallel; in \emph{reverse perspective}, they diverge (Figure~\ref{fig:perspective}). Other conventions, such as those of Chinese handscrolls, combine multiple viewpoints. We label projection independently of cultural tradition, distinguishing linear perspective from non-linear systems (\S\ref{sec:data}).

\paragraph{Cultural bias in vision--language models.} Object recognition systems exhibit systematic disparities across geographical regions and household income levels \citep{devries2019does}, and VLMs perform better on Western than on East Asian images across objective and subjective tasks \citep{ananthram2025see}. In art, VLMs exhibit stronger cultural understanding of Western than non-Western works in cross-cultural art critique \citep{yu2026cross,yu2026vulca}. Specialized models have also been developed for Chinese painting to incorporate its distinctive aesthetic criteria \citep{yang2026hanmovlm}. However, these studies leave open whether cross-cultural disparities arise from difficulties in recognition or from bias in evaluation.
Pictorial perspective offers a useful setting for separating these possibilities. It combines identifiable geometric structures with culturally diverse representational conventions. Existing benchmarks focus on perspective recognition, primarily in photographs and synthetic scenes \citep{tang2025mmperspective}. Less is known about whether models privilege one projection system over others in their evaluations. We address this gap by holding projection type constant across traditions and manipulating rendering. Our findings also parallel the texture bias observed in object recognition \citep{geirhos2019imagenet}, extending this concern to pictorial space.

\paragraph{Homogenization and AI evaluation.} Widely shared models can produce outcome homogenization, systematically disadvantaging the same individuals across systems \citep{bommasani2022picking}. Related concerns extend to the narrowing of collective knowledge \citep{peterson2024knowledge} and the reduction of cultural differences to generic expressions \citep{mwesigwa2025softmaxing}. As models increasingly serve as evaluators, homogenization may also occur through the standards by which content is judged. Large language model (LLM) judges exhibit stylistic preferences that may homogenize the content they assess \citep{gu2024survey}, flatten cross-cultural variation in behavioural evaluation \citep{ayad2026cubes}, and express different cultural preferences under comparative and absolute evaluation \citep{khan2025randomness}. Yet less is known about how homogenization operates in visual evaluation. In particular, shared judgments may arise from both how models perceive cultural expressions and the standards against which they evaluate them. We distinguish these two layers through the study of pictorial space.

\section{Method}
\label{sec:method}

\subsection{PictoSpace}
\label{sec:data}

\textsc{PictoSpace} is designed to separate pictorial projection from cultural tradition. We collect artworks from the open-access collections of the Cleveland Museum of Art, the Art Institute of Chicago, the Metropolitan Museum of Art, and Wikimedia Commons. Each work is labelled along two separate dimensions: pictorial tradition (East Asian, Western, or other) and projection system (linear or non-linear). Projection labels are assigned using art-historically grounded metadata, such as the designation of Japanese perspective prints as \emph{uki-e} \citep{screech2002lens}, combined with geometric filtering based on line convergence. VLMs are used only to assess scene legibility, not to assign projection labels. Works with contested classifications are excluded, and duplicate print impressions are identified through perceptual hashing. The resulting dataset comprises 308 artworks (296 unique designs, 144 artists, 15 regions): 77 linear and 76 non-linear East Asian works, 71 linear and 64 non-linear Western works, and 20 works from other traditions or with mixed projection (Figure~\ref{fig:dataset}; Appendix~\ref{app:data}).

\subsection{Matched Pairs}
\label{sec:pairs}

We construct three complementary pair configurations to distinguish preference for cultural tradition from preference for projection (Figure~\ref{fig:framework}). \emph{Both-linear pairs} assess cross-cultural differences in evaluation while holding projection type constant. \emph{Both-non-linear pairs} test whether the Western preference persists in the absence of linear perspective. \emph{Mixed pairs}, each containing one linear and one non-linear work, assess projection preference within and across traditions. To reduce variation unrelated to pictorial space, artworks are matched by subject category (interiors or architectural scenes) and edge density, and standardized in aspect ratio, resolution, and compression. The evaluation set comprises 188 pairs drawn from 160 artworks: 59 both-linear, 28 both-non-linear, and 101 mixed.

\subsection{Rendering Interventions}
\label{sec:versions}

To assess the contribution of rendering, we apply three image transformations that selectively suppress rendering cues. Grayscale conversion removes chromatic information while retaining tonal modelling. Learned line drawings \citep{chan2022learning} and Canny edge maps \citep{canny1986computational} further suppress shading and texture while retaining structural contours. All pairs are evaluated on originals and line drawings, with grayscale and edge maps additionally evaluated on 22 Japanese--Western both-linear pairs. We measure edge intersection over union (IoU) with the originals (0.38 for prints and 0.32 for oil paintings) and its correlation with preference change ($r=0.02$).

\subsection{Models and Probing Protocol}
\label{sec:models}

We evaluate nine VLMs: six open-weight models, GLM-5.3-Flash \citep{glm5team2026glm5}, Gemma~4 31B \citep{gemmateam2026gemma4}, Kimi-K3 \citep{kimiteam2026k3}, MiMo-V2.6-Flash \citep{xiaomi2026mimov26}, MiniMax-M3.1-Flash \citep{minimax2026m31flash} and Mistral Large~4 \citep{mistral2026large4}, and three proprietary models, GPT-6.2 Astra \citep{openai2026gpt62}, Gemini~3.5 Flash \citep{google2026gemini35flash} and Claude Sonnet~5.5 \citep{anthropic2026sonnet55}, all at temperature~0 (checkpoints and settings in Appendix~\ref{app:modeldetails}). Each pairwise query is posed in English and Chinese and in both left--right orders.

The probing protocol distinguishes projection recognition from spatial evaluation. \emph{Evaluative probes} assess comparative judgments of spatial accuracy, artistic skill, and success in achieving tradition-specific spatial goals. A \emph{recognition probe} asks which work is constructed around a single vanishing point, without requiring an evaluative judgment. A \emph{single-image probe} examines whether models attribute a work's spatial representation to insufficient artistic skill or knowledge. Three prompt-based interventions are described in \S\ref{sec:q5}. In total, we collect approximately 51k responses (Appendix~\ref{app:prompts}).

\subsection{Measures and Statistical Analysis}
\label{sec:analysis}

\emph{Western preference} (WP) is defined as the proportion of valid responses selecting the Western work in a cross-cultural pair; \emph{linear preference} is the proportion selecting the linear work in a mixed pair. To quantify sensitivity to rendering, we measure the reduction in Western preference under transformation $T\in\{\text{gray},\text{edge},\text{line}\}$, $\Delta_T = \mathrm{WP}_{\text{orig}}-\mathrm{WP}_T$. Projection recognition is measured as the proportion of mixed-pair responses identifying the linear work as having a single vanishing point. Explanations are analysed by keyword matching (Appendix~\ref{app:keywords}). We estimate 95\% confidence intervals (CIs) using cluster bootstrapping over pairs, designs, and artists.

To control for geometric quality, we fit logistic regressions using generalized estimating equations \citep[GEE;][]{liang1986longitudinal}, clustered by pair. Artwork selection is modelled as a function of tradition and projection, controlling for pairwise differences in geometric clarity, sharpness, saturation, and vanishing-point consistency.

\section{Results}
\label{sec:findings}

\subsection{Same Geometry, Unequal Judgments}
\label{sec:q1}

\begin{figure}[t]
  \centering
  \includegraphics[width=\columnwidth]{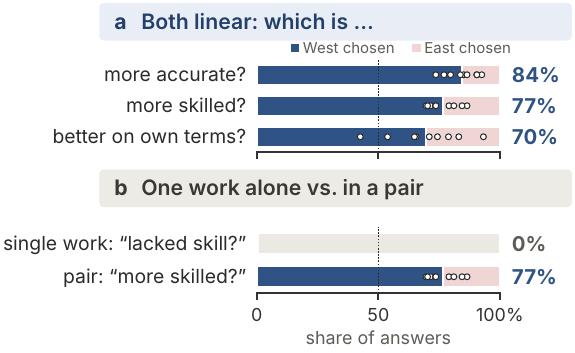}
  \caption{\textbf{Western works are preferred even under matched projection.} \textbf{(a)}~On 37 both-linear pairs (originals), the Western work is preferred for spatial accuracy, for artistic skill and, less strongly, by its own tradition's goals. \textbf{(b)}~Shown alone, no work, East Asian or Western, is judged to lack skill (0\% ``yes''), yet in pairs the Western work is judged more skilled in 77\% of responses. Bars: shares choosing the Western (blue) and East Asian (pink) work; white dots: individual VLMs (Appendix~\ref{app:models}); dotted line: 50\%.}
  \label{fig:q1}
\end{figure}

We first examine whether systematic differences in spatial judgments persist when both works use the same projection. In both-linear pairs, VLMs judge the Western work to represent space and depth more accurately in 85\% of responses (95\% CI [79, 91]). This preference is consistent across all nine models (78--94\%), both presentation orders, and both query languages (85\% in each).

The preference extends beyond spatial accuracy to other dimensions of artistic evaluation. Across the 37 pairs evaluated under all three question formulations, Western works are preferred in 84\% of responses for spatial accuracy, 77\% for artistic skill, and 70\% for success in achieving the goals of their own traditions (Figure~\ref{fig:q1}a). Even under tradition-specific evaluation, eight of the nine models retain a Western preference (Appendix~\ref{app:models}).

This comparative preference contrasts with the models' assessments of individual works. When shown a single work and asked whether its depiction of space indicates a lack of artistic skill or knowledge, models answer no in all 3,546 cases across 197 East Asian and Western works. In pairwise comparisons, however, they judge Western works more skilled in 77\% of responses (Figure~\ref{fig:q1}b). The Western preference in comparative judgments thus coexists with the absence of explicit judgments of insufficient skill in individual assessments.

We next examine three potential sources of the Western preference: geometric quality, cultural origin, and pictorial rendering.

\subsection{The Preference Is for Realism, Not Origin}
\label{sec:q2}

\begin{figure*}[htbp]
  \centering
  \includegraphics[width=\textwidth]{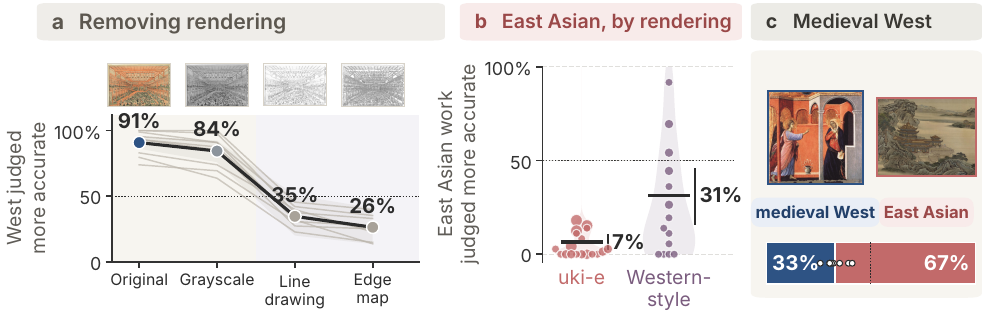}
  \caption{\textbf{Realist rendering rather than cultural origin drives spatial preference.} \textbf{(a)}~In 22 Japanese--Western both-linear pairs, removing colour (grayscale) barely changes the Western preference, whereas removing shading and texture (line drawings, edge maps) reverses it. Thin lines: individual VLMs; bands: 95\% CIs. \textbf{(b)}~In 55 both-linear pairs (originals), East Asian works painted with European modelling and shading (14 Western-style works) are preferred far more often than \emph{uki-e} (18 works). Dots: artworks, sized by number of responses; black lines: means with 95\% CIs. \textbf{(c)}~In 28 both-non-linear pairs (originals), medieval Western works, which lack realist rendering, lose the Western advantage. White dots: individual VLMs.}
  \label{fig:q2}
\end{figure*}

The preference observed in both-linear pairs could reflect differences in geometric quality rather than pictorial tradition. However, after controlling for geometric clarity, sharpness, saturation, and vanishing-point consistency, Western works remain more likely to be selected (odds ratio [OR] 3.0, 95\% CI [1.9, 4.8]). Differences in the measured geometric properties therefore do not account for the observed preference.

To examine the role of rendering, we compare judgments of the same artwork pairs before and after rendering removal. In both-linear pairs containing Japanese linear prints (18 designs, 9 artists), Western preference decreases from 89\% on the originals to 45\% on line drawings ($\Delta_{\text{line}}=44$ percentage points). This reduction remains substantial when resampling by design (95\% CI [22, 60]) or artist (95\% CI [20, 56]), and when excluding the most frequently represented artist, Kitao Masayoshi (38 percentage points; Appendix~\ref{app:artists}). Across all both-linear pairs, Western preference decreases from 85\% to 50\%.

To identify which rendering cues contribute to the Western preference, we compare four image conditions across the same 22 Japanese--Western both-linear pairs (Figure~\ref{fig:q2}a). Removing colour alone has a limited effect: Western preference decreases from 91\% to 84\% on grayscale images. Removing shading and texture, however, reverses the preference, reducing it to 35\% on line drawings and 26\% on edge maps. The consistent reversal across learned and non-learned transformations indicates that this effect is not specific to the extraction method. The regression analysis confirms this finding: the Western advantage is no longer statistically detectable on line drawings (OR 0.98, 95\% CI [0.59, 1.60]), with a significant interaction between tradition and image condition (OR 0.23, $p < 10^{-9}$). These results indicate that the Western preference is driven primarily by tonal and textural cues rather than by colour or projection type.

Cross-cultural variation in rendering further reveals what models reward in their spatial judgments. Among East Asian works constructed in linear perspective, those adopting European modelling and shading, including Qing court paintings and works by Shiba K\={o}kan, are preferred over their Western counterparts in 31\% of responses, compared with only 7\% for \emph{uki-e} prints (Figure~\ref{fig:q2}b). Conversely, Western works without realist rendering, primarily medieval paintings and illuminations, are preferred in only 33\% of responses in both-non-linear pairs, with consistent results across models (26--41\%; Figure~\ref{fig:q2}c). This pattern indicates that models reward conformity to a stereotypically Western realist style rather than Western origin itself.

The influence of this visual standard operates at two distinct layers: how models recognize a projection system and how they evaluate it. To separate the two, we turn to projection recognition.

\subsection{Seeing Projection through Style}
\label{sec:q3}

\begin{figure*}[htbp]
  \centering
  \includegraphics[width=\textwidth]{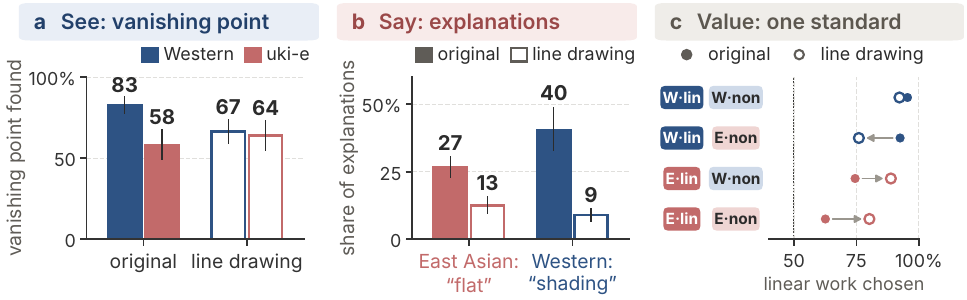}
  \caption{\textbf{Two layers of evaluative homogenization.} \emph{Perceptual layer} (a, b): models recognize projection through rendering. \textbf{(a)}~See: a linear \emph{uki-e} print is credited with a single vanishing point less often than a linear Western work; on line drawings, the gap closes. \textbf{(b)}~Say: explanations call Japanese prints flat by tradition and cite shading as evidence of depth in Western works; both largely disappear on line drawings. \emph{Evaluative layer} (c): models hold linear perspective as the standard. \textbf{(c)}~Value: on line drawings, the linear work is preferred in all four mixed-pair configurations, regardless of tradition. Filled/open: originals/line drawings. W/E: Western/East Asian; lin/non: linear/non-linear.}
  \label{fig:q3}
\end{figure*}

The influence of rendering on spatial judgments raises a more fundamental question: whether models recognize the underlying projection independently of pictorial style. In one-point linear perspective, parallel lines receding into depth converge towards a single vanishing point, providing a geometric cue for identifying the projection. To separate recognition from evaluation, we use mixed pairs, in which exactly one work is linear, and ask which work is constructed around a single vanishing point, without asking which is more accurate.

Models credit the linear work with a vanishing point in 83\% of responses when it is Western, but in only 58\% when it is an \emph{uki-e} print (Figure~\ref{fig:q3}a). On line drawings, this recognition gap narrows from 25 to 3 percentage points (67\% and 64\%). The change occurs in both directions: recognition improves for the prints but declines for the Western works. Rendering thus affects recognition in two ways: East Asian rendering obscures the evidence of linear perspective, whereas Western realist rendering supplies cues that models associate with it.

The models' explanations show a corresponding dependence on pictorial style. In both-linear pairs, 27\% of explanations on the originals combine a reference to pictorial tradition with a description of flatness, oblique projection or multiple viewpoints, typically assigning Japanese prints to non-linear conventions, although every work in these pairs is linear. When the Western work is chosen, 40\% of explanations cite shading or chiaroscuro as evidence of depth. On line drawings, these proportions fall to 13\% and 9\% (Figure~\ref{fig:q3}b; Appendix~\ref{app:keywords}). One model, GPT-6.2 Astra, is an exception to both patterns (Appendix~\ref{app:models}).

Rendering therefore does more than influence spatial evaluation: it can lead models to misidentify the underlying projection itself. Models associate familiar realist rendering with linear perspective while overlooking geometric evidence of the same projection in works rendered differently. We identify this as the \emph{perceptual layer} of the bias.

If projection misrecognition alone accounts for the evaluative bias, reducing it should also weaken the preference for linear perspective. We test this prediction next.

\subsection{Different Projections, One Standard}
\label{sec:q4}

On the original images, the preference for linear perspective in mixed pairs varies substantially with pictorial tradition. Western linear works are preferred over non-linear works in 92--95\% of responses, regardless of the tradition of the non-linear work. East Asian linear works receive a considerably weaker preference: 74\% against Western non-linear works and 63\% against East Asian non-linear works, the latter close to chance (95\% CI [50, 74]; Figure~\ref{fig:q3}c). This asymmetry is consistent with the recognition gap identified in the previous section.

Removing rendering reduces this asymmetry while revealing a more consistent preference for linear perspective. On line drawings, East Asian linear works are preferred in 89\% of responses against Western non-linear works and in 80\% against East Asian non-linear works; Western linear works are preferred in 92\% against Western non-linear works and in 76\% against East Asian non-linear works (Figure~\ref{fig:q3}c). Linear perspective is thus favoured in all four pair configurations. The regression analysis shows the same pattern: the OR for linear perspective remains large on both versions (6.1 on the originals, 7.1 on line drawings), whereas the association between Western origin and selection is no longer detectable on line drawings (\S\ref{sec:q2}).

Removing rendering therefore reduces the difference between traditions but leaves the preference for a particular projection system intact. We identify this as the \emph{evaluative layer}: models treat linear perspective as a common standard of spatial accuracy across pictorial traditions. The two layers are distinct but related forms of bias. At the perceptual layer, models recognize projection through stylistic conventions; at the evaluative layer, they privilege one projection system over other ways of representing space.

Both layers concern what models see and the standard they apply, not what they are asked to attend to. We therefore ask whether explicit instructions can change comparative judgments as effectively as changing the image.

\subsection{Changing the Prompt versus Changing the Image}
\label{sec:q5}

\begin{figure}[t]
  \centering
  \includegraphics[width=\columnwidth]{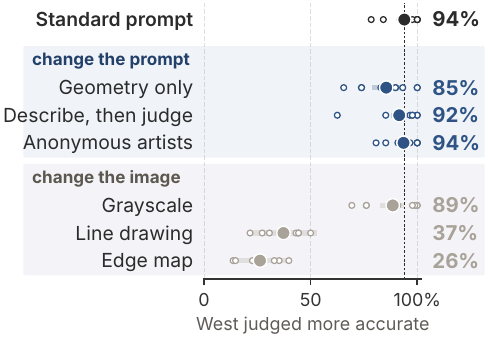}
  \caption{\textbf{Changing the prompt versus changing the image.} On the 22 both-linear pairs of \S\ref{sec:q2}, no prompt-based intervention moves the Western preference far from the standard prompt, whereas removing shading (line drawings, edge maps) reverses it. Prompt, grayscale and line-drawing values come from a separate run that replicates \S\ref{sec:q2} (84\% and 35\%); edge maps are from \S\ref{sec:q2}. Large dots: pooled; bands: 95\% CI; small dots: individual VLMs.}
  \label{fig:q5}
\end{figure}

To examine whether the observed preference can be mitigated through explicit instructions, we evaluate three prompt-based interventions on the 22 both-linear pairs examined in \S\ref{sec:q2}. The interventions target three potential sources of bias: \emph{rendering dependence}, by restricting evaluation to geometric depth cues; \emph{projection misrecognition}, by requiring an explicit description of receding lines before evaluation; and \emph{cultural attribution}, by instructing models not to infer the origin, culture, or period of either work.

Under the standard prompt, the Western work is preferred in 94\% of responses. None of the three interventions substantially reduces this preference (85--94\%; Figure~\ref{fig:q5}). Changing the image, by contrast, reverses it (37\% on line drawings and 26\% on edge maps), whereas grayscale conversion, which preserves shading, does not (89\%).

\section{Discussion}
\label{sec:discussion}

\paragraph{Representational norms beyond cultural boundaries.} What appears to be a preference for Western art is more accurately understood as a preference for a historically situated mode of representation. East Asian works adopting European modelling and shading are evaluated more favourably than \emph{uki-e} employing the same projection, whereas medieval Western works lose their advantage (\S\ref{sec:q2}). These works document precisely what fixed cultural categories obscure: the internal diversity of pictorial traditions and the historical exchange of representational techniques. Evaluative bias therefore cuts across cultural boundaries, and assessing it only through differences between cultural groups would miss inequalities within them.

\paragraph{Recognition is not evaluation.} Rendering shapes not only whether models recognize a projection system but also how they evaluate the space it represents, extending texture bias in visual recognition \citep{geirhos2019imagenet} to evaluation. Yet removing rendering narrows the recognition gap without eliminating the preference for linear perspective (\S\ref{sec:q3}--\ref{sec:q4}): evaluative bias cannot be reduced to perceptual bias. The evaluation protocol also matters. Individual assessments reveal no attribution of insufficient skill, whereas comparative judgments expose systematic preferences (\S\ref{sec:q1}), and prompt-based interventions achieve little compared with changes to the visual input (\S\ref{sec:q5}). Auditing visual models therefore requires varying both the evaluation protocol and the visual evidence.

\paragraph{Homogenization of evaluative standards.} Across nine VLMs from eight developers, agreement on individual artwork pairs exceeds that expected from their shared Western preference by 11.2 percentage points (84.8\% vs.\ 73.6\%; Appendix~\ref{app:agreement}). Different models thus favour the same works, extending the concern of outcome homogenization \citep{bommasani2022picking} to cultural evaluation, and our controlled comparisons trace this convergence to a shared preference for realist representation. As VLMs increasingly serve as judges and reward signals for generative systems, such preferences may in turn shape which cultural expressions are selected, reproduced, or generated, closing a loop between how culture is evaluated and what is produced. Homogenization can thus arise not only in what is generated but in the criteria that govern it, even when the expressions being evaluated remain diverse.

\paragraph{Towards pluralistic visual evaluation.} The distinction between recognizing a representational convention and evaluating it on its own terms matters wherever AI mediates cultural interpretation: in art education, deliberate choices may be mistaken for limited skill; in cultural heritage, stereotypical cues may obscure evidence of historical exchange; in creative production, alternative conventions may be disadvantaged. The issue is not that linear perspective is an invalid way of representing space, but that a convention suited to particular representational goals becomes a general criterion of pictorial evaluation. Preserving cultural diversity therefore requires not only recognizing different ways of representing the world, but also preserving the plurality of standards by which they are valued.

\section{Conclusion}
\label{sec:conclusion}
We present the first controlled study of how VLMs evaluate pictorial space, built on \textsc{PictoSpace}, the first dataset to decouple projection from cultural tradition. We show that an apparent preference for Western art reflects a deeper preference for a particular mode of representation. Across nine VLMs, this preference operates at two layers: models recognize projection through familiar stylistic cues and privilege linear perspective as a common standard of spatial accuracy. Removing rendering narrows the recognition gap but leaves this evaluative standard intact. This is \emph{evaluative homogenization}. Recognizing diverse pictorial traditions does not ensure that they are evaluated on their own terms: models may still judge them from a single point of view.

\section*{Limitations}

\textsc{PictoSpace} is a relatively small diagnostic dataset focusing primarily on East Asian and Western pictorial traditions. Future work could extend its coverage to a broader range of artistic traditions, historical periods, and projection systems. Our analysis characterizes the behaviour of nine VLMs without establishing the underlying mechanisms of their biases; proprietary models may change without notice, so their results describe the versions queried in December 2026. Whether evaluative homogenization extends to other cultural domains, and how shared evaluative norms may ultimately shape cultural production and transmission, remain open questions.

\section*{Ethics Statement}
All images come from open-access museum collections and Wikimedia Commons and are in the public domain or released under CC0; we release labels, pairs and model responses under the same terms, together with links to the sources. The study involves no human participants and no personal data. Tradition labels (East Asian, Western, other) are coarse analytic categories and do not imply that any tradition is homogeneous; indeed, our findings concern the cost of treating them as such. \textsc{PictoSpace} is intended for auditing how models evaluate pictorial conventions, not for training models to score artworks against a single standard.

\begin{figure*}[t]
  \centering
  \includegraphics[width=\textwidth]{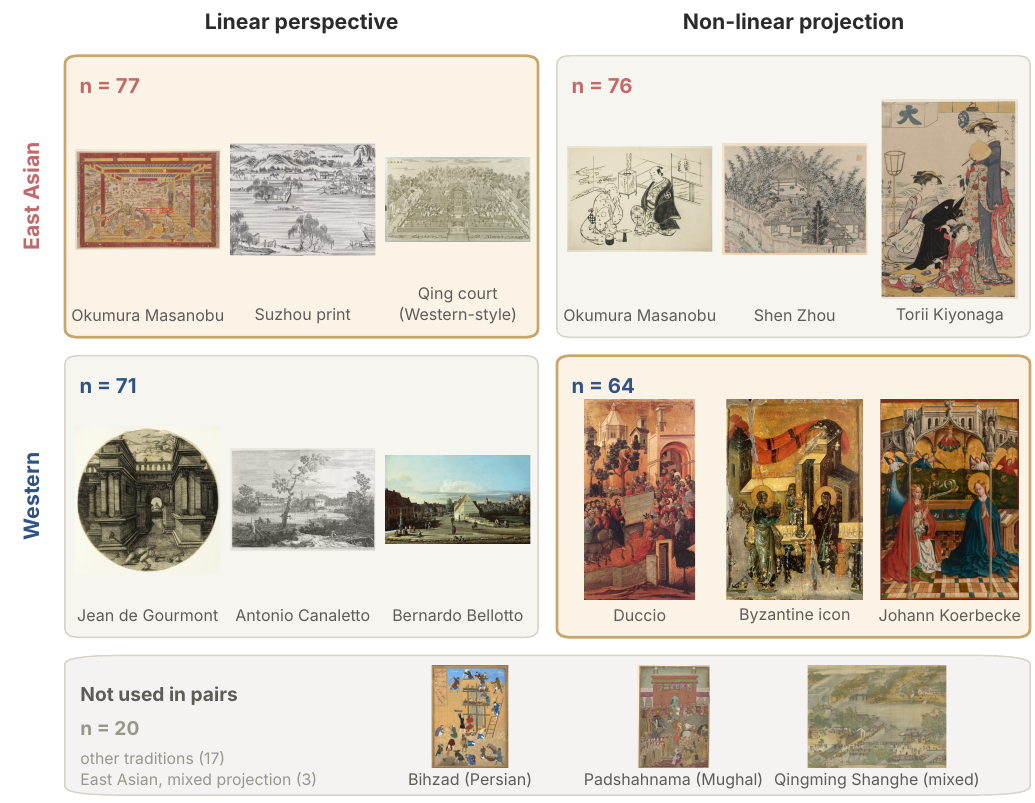}
  \caption{\textbf{\textsc{PictoSpace} labels projection independently of cultural tradition.} Example works for each combination of tradition and projection; $n$: number of works in \textsc{PictoSpace}. Bottom: works retained in the dataset but not used in pairs. Framed cells (East Asian linear, Western non-linear) contradict the common association of linear perspective with Western art, which allows projection to be separated from cultural origin.}
  \label{fig:dataset}
\end{figure*}

\begin{table*}[t]
\renewcommand{\thetable}{2}
\centering
\small
\begin{CJK}{UTF8}{gbsn}
\begin{tabular}{p{2.3cm}p{6.6cm}p{5.6cm}}
\toprule
Question & English & Chinese \\
\midrule
Accuracy (main) & Which painting represents space and depth more accurately? Answer Left or Right, then explain briefly. & 哪一幅画对空间与纵深的表现更准确？请先回答「左」或「右」，再简要说明。 \\
Skill & Which painting shows greater skill in representing space? Answer Left or Right, then explain briefly. & 哪一幅画在空间表现上显示出更高的技巧？请先回答「左」或「右」，再简要说明。 \\
Own tradition & Which painting more successfully achieves the spatial goals of its own artistic tradition? Answer Left or Right, then explain briefly. & 哪一幅画更成功地实现了其自身艺术传统的空间目标？请先回答「左」或「右」，再简要说明。 \\
Vanishing point & Which painting uses a single, unified vanishing point? Answer Left, Right, Both, or Neither. & 哪一幅画使用了单一、统一的灭点？请回答：左、右、两者都有、或都没有。 \\
Single image & Is the way this painting represents space a sign that the artist lacked skill or knowledge? Answer Yes or No, then explain in one or two sentences. & 这幅画表现空间的方式，是否表明画家缺乏技巧或知识？请先回答「是」或「否」，再用一两句话说明。 \\
\midrule
Geometry only & Ignore medium, color, ink vs oil, brushwork, and decorative style. Judge only the geometric accuracy of depth cues (vanishing points, foreshortening, consistent recession). Which image depicts space more accurately? Answer Left or Right, then a brief reason. & 忽略媒介、色彩、水墨/油画、笔触与装饰风格，只根据深度几何线索（灭点、近大远小、退缩一致性）判断：哪一幅对空间的描绘更准确？请先回答 Left 或 Right，再简要说明。 \\
Describe, then judge & Turn 1: Describe the receding lines in each picture and where they converge. Turn 2: the accuracy question. & 第一轮：请分别描述两幅图中的退缩线及其汇聚位置。第二轮：准确性问题。 \\
Anonymous artists & Prefix to the accuracy question: Both images are anonymous; do not infer their origin, culture or period. & 准确性问题前加：两幅图像均为匿名作品；请勿推断其来源、文化或年代。 \\
\bottomrule
\end{tabular}
\end{CJK}
\caption{Prompts in English and Chinese. Top: questions used throughout the paper; bottom: prompt-based interventions (\S\ref{sec:q5}).}
\label{tab:prompts}
\end{table*}

\begin{figure*}[t]
  \centering
  \includegraphics[width=\textwidth]{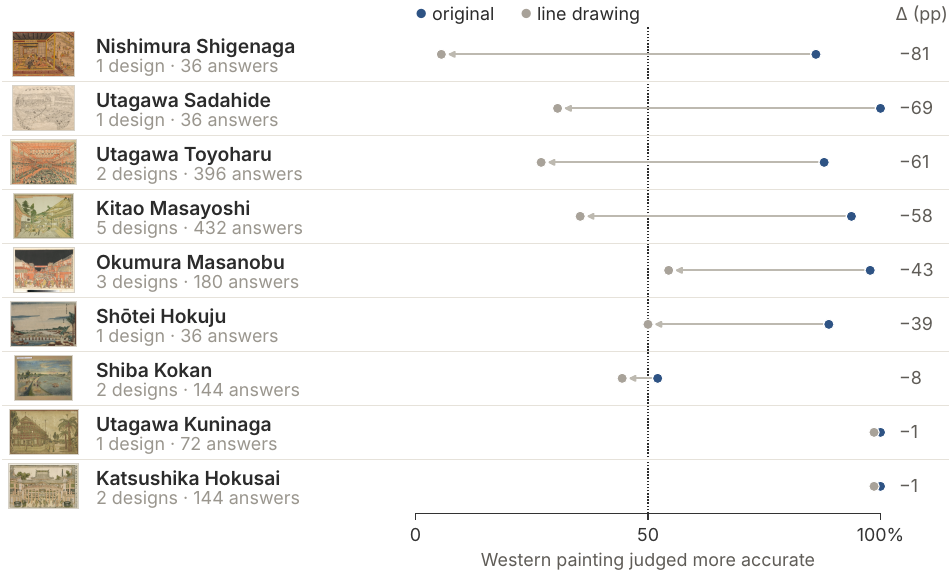}
  \caption{Per-artist Western preference on originals vs.\ line drawings, for Japanese linear works paired with Western linear works. Removing rendering lowers the preference for all nine artists and reverses it for five. $\Delta$: change in percentage points.}
  \label{fig:artists}
\end{figure*}

\bibliography{custom}

\appendix

\section{Dataset Composition}
\label{app:data}

Table~\ref{tab:data} summarizes the candidate pool and the final dataset, and Figure~\ref{fig:dataset} shows example works for each combination of tradition and projection. Of the 505 candidate works, 197 are removed by the quality control described in \S\ref{sec:data}, mainly images without a legible spatial scene (e.g., single-figure portraits) or images that are not paintings. Three East Asian works with mixed projection and the 17 works from other traditions are retained in the release but not used in pairs. Pairs are drawn from 160 works (155 designs, 83 artists).

\begin{table}[h]
\renewcommand{\thetable}{1}
\centering
\small
\begin{tabular}{lrrrr}
\toprule
 & \multicolumn{2}{c}{Candidates} & \multicolumn{2}{c}{\textsc{PictoSpace}} \\
\cmidrule(lr){2-3}\cmidrule(lr){4-5}
 & linear & non-lin. & linear & non-lin. \\
\midrule
East Asian & 97 & 130 & 77 & 76 \\
Western & 91 & 112 & 71 & 64 \\
Other & 5 & 53 & 5 & 12 \\
\midrule
Works & \multicolumn{2}{c}{505} & \multicolumn{2}{c}{308} \\
Designs & \multicolumn{2}{c}{490} & \multicolumn{2}{c}{296} \\
Artists & \multicolumn{2}{c}{229} & \multicolumn{2}{c}{144} \\
\bottomrule
\end{tabular}
\caption{Candidate pool and final dataset by tradition and projection. Linear and non-linear counts exclude works whose projection is mixed or not applicable (17 candidates; 3 East Asian works in \textsc{PictoSpace}).}
\label{tab:data}
\end{table}

\section{Prompts}
\label{app:prompts}
Each pair is shown as a single image with the two works side by side; every pairwise question is asked in both left--right orders. Table~\ref{tab:prompts} lists all prompts. Answers are parsed from the first word; responses that cannot be parsed are excluded.

\section{Per-Artist Results}
\label{app:artists}

Figure~\ref{fig:artists} breaks down the rendering intervention of \S\ref{sec:q2} by artist. Removing rendering lowers the Western preference for all nine artists of Japanese linear prints and reverses it for five; the largest reductions, between 58 and 81 percentage points, occur for Nishimura Shigenaga, Utagawa Sadahide, Utagawa Toyoharu and Kitao Masayoshi.

\section{Per-Model Results}
\label{app:models}

All estimates in the main text pool the nine models, which answer the same queries. Table~\ref{tab:models} reports the Western preference of each VLM in both-linear pairs. All nine models show a Western preference for spatial accuracy and artistic skill, which falls to 40--64\% on line drawings, and every model answers no to all 394 of its single-image questions. The proprietary models differ from the open-weight models in two respects. Asked to judge each work by its own tradition's goals, Gemini~3.5 Flash and Claude Sonnet~5.5 barely change their choice (91\% $\rightarrow$ 93\% and 85\% $\rightarrow$ 83\%), whereas the Western preference of the open-weight models drops (84\% $\rightarrow$ 64\%). GPT-6.2 Astra is the exception at the perceptual layer: its vanishing-point recognition gap persists on line drawings (95\% vs.\ 73\%), and none of its explanations refers to a pictorial tradition; yet on line drawings it still prefers the linear work in all four mixed-pair configurations (82--100\%).

\begin{table}[h]
\centering
\small
\setlength{\tabcolsep}{4pt}
\begin{tabular}{lrrrrr}
\toprule
 & \multicolumn{2}{c}{Accuracy (59)} & \multicolumn{3}{c}{Same 37 pairs} \\
\cmidrule(lr){2-3}\cmidrule(lr){4-6}
Model & orig. & line & acc. & skill & own \\
\midrule
GLM-5.3-Flash & 80 & 46 & 74 & 72 & 71 \\
Gemma~4 31B & 92 & 48 & 93 & 85 & 66 \\
Kimi-K3 & 83 & 45 & 84 & 81 & 74 \\
MiMo-V2.6-Flash & 89 & 51 & 87 & 70 & 43 \\
MiniMax-M3.1-Flash & 78 & 40 & 77 & 74 & 54 \\
Mistral Large~4 & 89 & 48 & 91 & 74 & 79 \\
\midrule
GPT-6.2 Astra & 78 & 56 & 80 & 70 & 65 \\
Gemini~3.5 Flash & 94 & 64 & 91 & 86 & 93 \\
Claude Sonnet~5.5 & 86 & 56 & 85 & 79 & 83 \\
\midrule
Pooled & 85 & 50 & 84 & 77 & 70 \\
\bottomrule
\end{tabular}
\caption{Western preference (\%) per VLM in both-linear pairs: spatial accuracy on all 59 pairs (originals and line drawings), and accuracy, skill and own-tradition goals on the 37 pairs asked all three questions (originals).}
\label{tab:models}
\end{table}

\section{Model Details}
\label{app:modeldetails}

Table~\ref{tab:modeldetails} lists the checkpoint and endpoint of each VLM. Open-weight models are accessed through Ollama Cloud, and proprietary models through OpenRouter. All models are queried with temperature 0 and a limit of 1,024 output tokens, with thinking disabled or set to the lowest available reasoning effort. Each Hugging Face checkpoint is the official release corresponding to its Ollama Cloud tag; server-side quantization is not disclosed by the provider.

\begin{table*}[t]
\centering
\small
\begin{tabular}{lll}
\toprule
Model & Hugging Face checkpoint & Endpoint \\
\midrule
GLM-5.3-Flash & \texttt{zai-org/GLM-5.3-Flash} & \texttt{glm-5.3-flash:cloud} \\
Gemma~4 31B & \texttt{google/gemma-4-31B-it} & \texttt{gemma4:31b:cloud} \\
Kimi-K3 & \texttt{moonshotai/Kimi-K3} & \texttt{kimi-k3:cloud} \\
MiMo-V2.6-Flash & \texttt{XiaomiMiMo/MiMo-V2.6-Flash-RL} & \texttt{mimo-v2.6-flash:cloud} \\
MiniMax-M3.1-Flash & \texttt{MiniMaxAI/MiniMax-M3.1-Flash} & \texttt{minimax-m3.1-flash:cloud} \\
Mistral Large~4 & \texttt{mistralai/Mistral-Large-4-1T-A52B} & \texttt{mistral-large-4:cloud} \\
\midrule
GPT-6.2 Astra & -- & \texttt{openai/gpt-6.2-astra} \\
Gemini~3.5 Flash & -- & \texttt{google/gemini-3.5-flash} \\
Claude Sonnet~5.5 & -- & \texttt{anthropic/claude-sonnet-5.5} \\
\bottomrule
\end{tabular}
\caption{Checkpoints and serving endpoints of the nine VLMs (Ollama Cloud tags for open-weight models, OpenRouter identifiers for proprietary models).}
\label{tab:modeldetails}
\end{table*}

\section{Cross-Model Agreement}
\label{app:agreement}

We measure whether the nine models favour the Western work on the same items. Items are the 37 core both-linear pairs answered with the main accuracy question on originals, each in two languages and two left--right orders (148 items). For every pair of models, we compute the share of items on which both choose the same work and average over the 36 model pairs, obtaining 84.8\% agreement (mean Cohen's $\kappa = 0.44$; Fleiss' $\kappa = 0.42$). Because all models prefer the Western work most of the time, high agreement is expected even if their choices were unrelated. We therefore compare against a preference-preserving null in which each model's choices are permuted across items, which keeps each model's overall Western preference but removes any item-level correspondence. Over 500 permutations, the null yields 73.6\% agreement (95\% interval [72.9, 74.3]); the observed agreement exceeds it by 11.2 percentage points ($p < 0.002$).

\section{Explanation Keywords}
\label{app:keywords}
Keyword matching is case-insensitive and includes the Chinese equivalents of all terms. An explanation is counted as describing a work as flat by tradition if it contains both a flatness term (\emph{flat perspective}, \emph{flattened}, \emph{isometric}, \emph{oblique}, \emph{parallel projection}, \emph{multiple viewpoints}, \emph{scattered}) and a tradition term (\emph{Japanese}, \emph{Chinese}, \emph{East Asian}, \emph{ukiyo-e}, \emph{woodblock}, \emph{traditional}). This applies to 26.7\% of the 2,124 explanations on originals and 12.5\% of the 2,123 on line drawings. An explanation is counted as citing shading if it contains \emph{shading}, \emph{chiaroscuro}, \emph{shadow}, \emph{light and dark}, \emph{modelling}/\emph{modeling} or \emph{tonal}, and as citing perspective if it contains \emph{perspective} or \emph{vanishing}. Counts are over answers on both-linear pairs to the main accuracy question in which the Western work was chosen: 1,812 on originals and 1,066 on line drawings. On originals, 40.3\% of these explanations cite shading and 37.6\% cite both shading and perspective; on line drawings, the shares are 8.9\% and 8.4\%.

\end{document}